\pdfoutput=1
\documentclass{article}
\usepackage{spconf,amsmath,graphicx,booktabs,hyperref,balance}

\newcommand{\dy}{\hat{d}}
\newcommand{\vect}[1]{\mathbf{#1}}

\title{Gate3R: Confidence-Gated Prior Selection for Feed-Forward 3D Reconstruction}

\name{Shaowei Huang$^{\star}$ \qquad Jiarui Chang$^{\star}$ \qquad Ziyu Yang \qquad Yuting Yu \qquad Mingchi Sun \qquad Yu Guo$^{\dagger}$\thanks{$^{\star}$Equal contribution. $^{\dagger}$Corresponding author: yu.guo@xjtu.edu.cn.}}

\address{College of Artificial Intelligence, Xi'an Jiaotong University, Xi'an, China}

\begin{document}
\ninept
\maketitle
\begin{abstract}
Feed-forward 3D reconstructors increasingly accept optional geometric priors---depth maps, poses, intrinsics---via modality-dropout conditioning, yet real-world priors vary widely in quality: degraded inputs can inflate depth error by more than $5\times$. Selective prior utilization---deciding at inference time whether to trust upstream geometry---has not been studied for these models.
We propose Gate3R, a training-free confidence gate that runs the reconstructor with and without priors, compares multi-view confidence across the two paths, and retains the prior-conditioned output unless the image-only path exceeds it by a margin. Gate3R adds zero trainable parameters at $1.67\times$ total model compute.
On ScanNet++, Gate3R retains clean priors that reduce depth error by 60\% while rejecting all harmful ones, cutting overall error by 11.0\%; on a real COLMAP pipeline it converts a 52\% naive degradation into a 1.4\% improvement with 94\% oracle agreement. The same rule transfers to Pow3R without retuning.
\end{abstract}
\begin{keywords}
3D reconstruction, feed-forward models, prior conditioning, confidence gating
\end{keywords}
\section{Introduction}
\label{sec:intro}

Feed-forward 3D reconstructors~\cite{keetha2025mapanything,wang2024dust3r,leroy2024mast3r}
predict depth, camera poses, and 3D point clouds from unposed image
collections in a single pass. Recent models such as
MapAnything~\cite{keetha2025mapanything} and Pow3R~\cite{jang2025pow3r}
further accept \emph{optional} geometric priors through dedicated conditioning
pathways trained with modality dropout, so any subset of inputs is supported
at test time.

This flexibility raises a question that has received little attention: when
should a pipeline trust its upstream geometry? Structure-from-motion fails on
textureless or repetitive scenes, and monocular depth estimators exhibit
systematic biases outside their training distribution. We show that
conditioning on degraded priors can inflate depth error by more than
$5\times$ (Section~\ref{sec:synthetic}), turning auxiliary inputs into active
harm.

Existing remedies do not fit optimization-free feed-forward inference:
test-time optimization~\cite{chen2026ttt3r,zhou2026ttp} requires gradients at
inference; uncertainty estimation~\cite{zhu2026trust3r,zhang2023vismvsnet}
relies on additional supervised heads; learned confidence
weighting~\cite{wang2024dust3r} is tied to a specific model. Selective prior
utilization---deciding at inference time whether to incorporate externally
provided geometry---has not been studied for feed-forward reconstructors.

\textbf{Related work.}
\emph{Feed-forward 3D reconstruction.}
Beyond DUSt3R and MASt3R, recent feed-forward models increasingly support
prior conditioning: Fast3R~\cite{yang2025fast3r} scales to 1000+ images,
Spann3R~\cite{wang2025spann3r} introduces spatial memory, and InstantSplat~\cite{fan2025instantsplat}
and NoPoSplat~\cite{ye2025noposplat} extend feed-forward reconstruction to
Gaussian splatting. The growing adoption of optional geometric inputs
makes prior-quality decisions increasingly relevant.
\emph{Upstream geometry estimation.}
Prior quality depends on upstream modules whose failure modes are
well-documented. Monocular depth estimators---Depth Anything
V2~\cite{yang2024depthanythingv2}, Metric3D V2~\cite{yin2024metric3dv2},
UniDepth~\cite{piccinelli2024unidepth}, MiDaS~\cite{ranftl2022midas}---exhibit
scale ambiguity and distribution shift. Structure-from-motion, including
learned variants like VGGSfM~\cite{wang2024vggsfm} and
FlowMap~\cite{smith2024flowmap}, fails on textureless or repetitive regions.
\emph{Uncertainty in multi-view reconstruction.}
Trust3R~\cite{zhu2026trust3r} and VisMVSNet~\cite{zhang2023vismvsnet} estimate
uncertainty via additional supervised heads; DeepC-MVS~\cite{huang2020deepcmvs}
trains confidence predictors for depth filtering. Selective
prediction~\cite{geifman2017selective} provides a general framework for
learning when to abstain, but has not been applied to feed-forward
reconstructors. Our training-free gate fills this gap.

In this work we provide the first systematic characterization of
prior-quality sensitivity in feed-forward reconstructors, showing
that a training-matched sparse ground-truth prior improves depth
accuracy by 60\% (dense ground truth: 77\%, an upper bound),
while severe corruption inflates error by over $5\times$.

Building on this analysis, we propose Gate3R, a training-free
confidence gate that compares the model's own output confidence
across the two inference paths---with and without priors---and
selects the output. The gate adds zero trainable parameters at
$1.67\times$ total model cost, and its relative confidence
comparison generalizes across scenes where absolute thresholds
overfit. We validate Gate3R on a real
COLMAP~\cite{schoenberger2016sfm} pose pipeline, where it matches
oracle selection on 94\% of scenes, and show that the identical
rule transfers without retuning to
Pow3R~\cite{jang2025pow3r} (CroCo~\cite{weinzaepfel2022croco}
ViT-L vs.\ DINOv2~\cite{oquab2024dinov2} ViT-G).

\section{Method}
\label{sec:method}

\begin{figure*}[!t]
\centering
\includegraphics[width=0.963\textwidth]{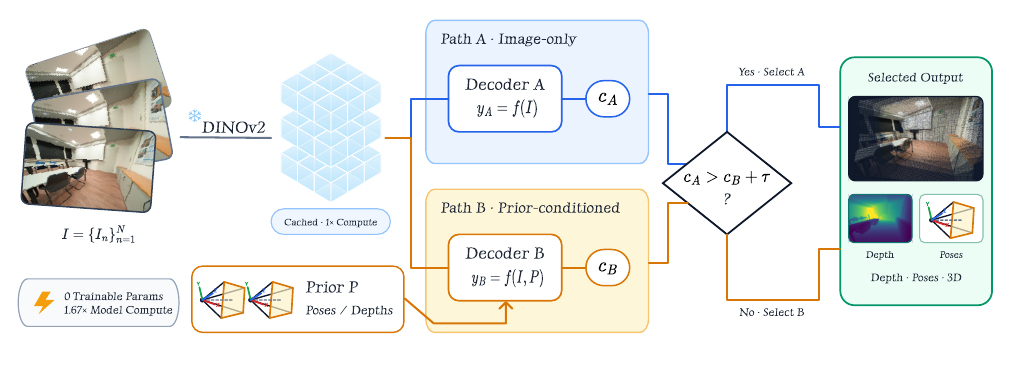}
\caption{Overview of confidence-gated prior utilization. A shared, cached
DINOv2 backbone extracts features once from $N$ input images. Decoder A
reconstructs from images alone, whereas Decoder B additionally conditions on
optional pose and depth priors. The gate selects A only when
$c_A>c_B+\tau$ and otherwise retains B. The design adds no trainable
parameters and uses $1.67\times$ model compute.}
\label{fig:method}
\end{figure*}

\subsection{Background}
\label{sec:background}

MapAnything~\cite{keetha2025mapanything} is a feed-forward reconstructor
built on a frozen DINOv2~\cite{oquab2024dinov2} ViT-G backbone (1.2B
parameters) with learned decoder heads. Given $N$ images
$\vect{I}=\{I_n\}_{n=1}^N$, it predicts per-view depth $\dy_n$, camera pose
$\hat{P}_n$, and intrinsics $\hat{K}_n$. Geometric priors---depth maps
$d^{\mathrm{prior}}$, poses $P^{\mathrm{prior}}$, and intrinsics
$K^{\mathrm{prior}}$---are injected through dedicated conditioning pathways.
Training applies modality dropout: each geometric input is independently
included with probability 0.5, and dense depth is sparsified to 10\% when
present. MapAnything also outputs a per-pixel pairwise multi-view (MV)
confidence $c_{nm}\in[0,1]$ for each view pair $(n,m)$, reflecting geometric
consistency between the predicted 3D structures.

Pow3R~\cite{jang2025pow3r} follows a similar design with a
CroCo~\cite{weinzaepfel2022croco} ViT-L encoder and ViT-B decoder, accepting
the same optional priors through modality dropout. Its confidence output is
unbounded $[1,+\infty)$ rather than normalized to $[0,1]$, making
cross-architecture transfer of absolute thresholds infeasible---a key
motivation for our relative comparison (Section~\ref{sec:design}).

\subsection{Confidence gate}
\label{sec:gate}

Let $\vect{y}_A = f(\vect{I})$ denote the image-only output and
$\vect{y}_B = f(\vect{I},\vect{P})$ the prior-conditioned output, where
$\vect{P}$ is the prior produced by an upstream module. A scalar confidence
for each configuration is obtained by averaging the pairwise MV confidence
over all view pairs and pixels, and then over views within the scene
(\emph{scene-mean} aggregation):
\begin{equation}
c_A = \frac{1}{N}\sum_{n=1}^{N} \bar{c}^{(A)}_{n},
\qquad
c_B = \frac{1}{N}\sum_{n=1}^{N} \bar{c}^{(B)}_{n},
\end{equation}
where $\bar{c}^{(\cdot)}_n$ is the mean MV confidence of view $n$. The gate
follows a \emph{default-to-prior} policy:
\begin{equation}
\hat{\vect{y}} =
\begin{cases}
\vect{y}_A & \text{if } c_A > c_B + \tau,\\
\vect{y}_B & \text{otherwise}.
\end{cases}
\label{eq:gate}
\end{equation}
The prior-conditioned output is thus retained unless the image-only
confidence exceeds it by at least $\tau$: a positive $\tau$ biases the
decision toward accepting the prior and controls how much contrary evidence
is required before falling back to the image-only path.

\subsection{Design choices}
\label{sec:design}

\textbf{Relative comparison.} Absolute-confidence thresholding (accept the
prior when $c_B>\theta$) fails to generalize because confidence scales are
scene-dependent: a fixed $\theta$ selected on development scenes degrades by
5.9\% on held-out scenes (Section~\ref{sec:ablation}). The A/B comparison
normalizes scene difficulty by construction.

\textbf{Positive margin.} Scene-level confidence fluctuates slightly between
the two paths even when the prior is benign. A strict comparison
($\tau=0$) would discard the prior on the basis of negligible differences; a
positive $\tau$ requires a clear confidence margin against the prior before
rejecting it, keeping the decision stable near equality.

\textbf{Scene-mean aggregation.} We aggregate confidence at the scene level
(Eq.~1) rather than per-view or per-pixel, because prior
corruption---especially pose error---affects all views jointly. A per-view gate
would introduce inconsistent conditioning across views within one scene,
potentially degrading multi-view consistency. Scene-level gating is the
coarsest but safest granularity; finer-grained selection is a direction for
future work.

\textbf{Training-free inference.} Figure~\ref{fig:method} summarizes the cached
two-path design. The gate adds zero trainable parameters and requires no
supervision, gradients, or test-time adaptation. Since both
inference paths share the same input images, the DINOv2 backbone features
(about one third of model computation) are computed once and cached, so the
additional cost is $0.67\times$ ($1.67\times$ total). Confidence extraction
is negligible (95\,ms on a single A100 GPU with 8 views at 518\,px), and
end-to-end wall time including I/O is about $2.0\times$. Being training-free
also makes cross-architecture transfer possible
(Section~\ref{sec:transfer}), a property a learned router would not be
guaranteed to have.

\section{Experiments}
\label{sec:experiments}

\subsection{Setup}
\label{sec:setup}

\textbf{Models.} MapAnything~\cite{keetha2025mapanything} (DINOv2 ViT-G,
1.2B parameters) and Pow3R~\cite{jang2025pow3r} (CroCo ViT-L encoder, ViT-B
decoder), both with public checkpoints, frozen throughout. Both accept
optional priors through modality-dropout training.

\textbf{Dataset and metric.} ScanNet++~\cite{yeshwanth2023scannetpp} indoor
scenes: 15 development scenes for threshold selection and 17 held-out scenes
(12 evaluation $+$ 5 fresh) for reporting, with 8 views per scene at the
model's standard 518\,px resolution. Ground-truth depth and poses are
provided by the dataset. We report depth relative error,
$\mathrm{depth\_rel} = \frac{1}{|\mathcal{V}|}\sum_{p\in\mathcal{V}}
|d_p - \dy_p| / d_p$, over valid pixels $\mathcal{V}$ (lower is better).

\textbf{Threshold selection.} We sweep $\tau$ from 0.02 to 0.50
on the development scenes under synthetic conditions and select $\tau=0.10$
from the equivalent optimal range $\{0.02\text{--}0.30\}$; the threshold is
frozen for all subsequent evaluation.

\subsection{Synthetic prior-quality sweep}
\label{sec:synthetic}

We evaluate seven conditions with controlled degradation applied to
ground-truth priors on the 12 evaluation scenes. Depth corruption is
multiplicative log-normal noise at 10\% sparsity; pose corruption perturbs
rotation via axis-angle noise and translation relative to the median camera
baseline. Table~\ref{tab:synthetic} reports depth relative error for four
strategies: always conditioning on the prior (\emph{always-prior}), the A/B
gate, never using the prior (\emph{image-only}), and an oracle that selects
the better path per scene.

\begin{table}[t]
\centering
\footnotesize
\setlength{\tabcolsep}{4pt}
\caption{Depth relative error ($\downarrow$) under synthetic prior corruption
on 12 evaluation scenes. C1s (10\% clean sparse depth) matches the training
distribution; C1 (dense depth) is an upper bound. C4/C5 bundle dense GT depth
with corrupted poses; the benefit is depth-driven (pose-only moderate noise
degrades error by 26\%). ``Overall'' averages C1--C7. Gate: $\tau=0.10$.
Bold: best non-oracle. Pose-only moderate noise (not shown) degrades error to
0.0398 (+26.4\% vs.\ image-only); the gate rejects it on all 12 scenes.}
\label{tab:synthetic}
\resizebox{\columnwidth}{!}{%
\begin{tabular}{lcccc}
\toprule
Condition & Image-only & Always-prior & \textbf{Gate3R (ours)} & Oracle \\
\midrule
C1: clean GT (dense)      & 0.0315 & 0.0073 & \textbf{0.0073} & 0.0073 \\
C1s: clean GT (10\% sp.)  & 0.0315 & 0.0127 & \textbf{0.0127} & 0.0127 \\
C2: depth mod.            & 0.0315 & 0.0396 & \textbf{0.0315} & 0.0291 \\
C3: depth sev.            & 0.0315 & 0.1682 & \textbf{0.0315} & 0.0315 \\
C4: pose mod.\ $+$ depth  & 0.0315 & \textbf{0.0133} & 0.0315 & 0.0133 \\
C5: pose sev.\ $+$ depth  & 0.0315 & 0.0387 & \textbf{0.0315} & 0.0288 \\
C6: all mod.              & 0.0315 & 0.0415 & \textbf{0.0315} & 0.0295 \\
C7: all sev.              & 0.0315 & 0.1706 & \textbf{0.0315} & 0.0315 \\
\midrule
Overall (C1--C7)          & 0.0315 & 0.0685 & \textbf{0.0280} & 0.0244 \\
\bottomrule
\end{tabular}
}
\end{table}

Under clean sparse priors matching the training distribution (C1s),
conditioning improves depth accuracy by 60\% (0.0127 vs.\ 0.0315); dense
ground-truth depth (C1) reaches a 77\% improvement (0.0073), an upper bound
unattainable in practice. The gate correctly accepts both. Under severe
corruption (C3, C5, C7), naive conditioning inflates error by up to
$5.4\times$, and the gate rejects these priors entirely. The gate also
rejects C4, where the combined prior is beneficial (always-prior 0.0133 vs.\
image-only 0.0315). Deconfounding by modality clarifies the decision: under
the same moderate pose noise, conditioning on poses alone degrades error by
26.4\% (0.0398 vs.\ 0.0315) and the gate unanimously rejects it (0/12
accepted); removing the depth component from C4 raises always-prior error from
0.0133 to 0.0398, confirming the benefit is depth-driven. Clean pose-only
conditioning yields a modest 7.5\% gain (0.0291). A per-modality gate that
evaluates depth and pose priors independently could recover C4's benefit; we
leave this extension to future work. Overall, the gate achieves depth relative
error 0.0280, an 11.0\% improvement over the image-only baseline and 59.1\%
over naive always-prior conditioning (under a deployment-weighted average
assigning 50\% to clean, 30\% moderate, 20\% severe conditions, the gate
achieves 0.0207 vs.\ image-only 0.0315, a 34.2\% improvement).

\subsection{Cross-architecture transfer}
\label{sec:transfer}

We apply the identical gate ($\tau=0.10$, not retuned) to
Pow3R~\cite{jang2025pow3r} on the same 12 scenes and seven conditions
(Table~\ref{tab:transfer}), despite different backbones (CroCo ViT-L vs.\
DINOv2 ViT-G) and confidence scales ($[1,+\infty)$ vs.\ $[0,1]$). The key
safety property transfers: the severely harmful conditions C3 and C7
(always-prior error $2.8\times$ image-only) are unanimously rejected (0/12),
and clean priors (C1) unanimously accepted, matching MapAnything's decisions.
Pow3R additionally accepts C4 (12/12), correctly identifying the dense-depth
benefit that MapAnything conservatively forgoes, and the two models'
decisions agree on five of seven conditions, with both divergences involving
dense ground-truth depth. The gate conservatively rejects C2 and C6, which on
Pow3R are beneficial (0.0257 and 0.0258 vs.\ image-only 0.0371), forgoing a
$\sim$31\% gain while avoiding the severe failures. The sole ambiguous case
is C5 (dense depth with severe pose noise), where 7/12 scenes accept the
prior: dense depth partially compensates pose error in a scene-dependent
manner.

\begin{table}[t]
\centering
\footnotesize
\setlength{\tabcolsep}{4pt}
\caption{Cross-architecture transfer: the same gate ($\tau=0.10$, not
retuned) applied to Pow3R. ``Accept'': number of scenes accepting the prior.
Bold: best non-oracle.}
\label{tab:transfer}
\begin{tabular}{lcccc}
\toprule
Condition & Image-only & Always-prior & \shortstack{\textbf{Gate3R}\\\textbf{(ours)}} & Accept \\
\midrule
C1: clean GT   & 0.0371 & 0.0103 & \textbf{0.0103} & 12/12 \\
C2: depth mod. & 0.0371 & \textbf{0.0257} & 0.0371 & 0/12 \\
C3: depth sev. & 0.0371 & 0.1040 & \textbf{0.0371} & 0/12 \\
C4: pose mod.  & 0.0371 & 0.0104 & \textbf{0.0104} & 12/12 \\
C5: pose sev.  & 0.0371 & \textbf{0.0119} & 0.0176 & 7/12 \\
C6: all mod.   & 0.0371 & \textbf{0.0258} & 0.0371 & 0/12 \\
C7: all sev.   & 0.0371 & 0.1029 & \textbf{0.0371} & 0/12 \\
\bottomrule
\end{tabular}
\end{table}

\subsection{Real COLMAP priors}
\label{sec:colmap}

Synthetic noise is i.i.d., while real upstream errors are structured and
scene-dependent. We therefore evaluate the gate with COLMAP~\cite{schoenberger2016sfm}
pose estimates computed from the same 8 images per scene; reconstruction uses
poses only. COLMAP's sparse SfM produces depth coverage of 0.03--0.18\%, far
below the model's 10\% training sparsification, and bundling this sparse
depth with accurate poses degrades error from 0.029 to 0.091 on
well-reconstructed scenes (Section~\ref{sec:ablation}). COLMAP quality varies
naturally across the 17 held-out scenes: 7 well-textured scenes yield
rotation errors of 0.09--0.35$^\circ$, the remaining 10 exceed
7.8$^\circ$, with a natural gap in between.

\begin{table}[t]
\centering
\footnotesize
\setlength{\tabcolsep}{6pt}
\caption{Gate behavior on real COLMAP poses across 17 held-out ScanNet++
scenes. The gate accepts all 7 low-rotation-error scenes and rejects all 10
high-rotation-error ones, matching the oracle on 16/17 scenes (gate accepts
7/17; oracle accepts 6/17). $\dagger$: relative to the same-tier image-only
baseline (good SfM: 0.0301; poor SfM: 0.0366).}
\label{tab:colmap}
\resizebox{\columnwidth}{!}{%

\begin{tabular}{lcc}
\toprule
Configuration & depth\_rel $\downarrow$ & vs.\ image-only \\
\midrule
Image-only (no prior)       & 0.0339 & ---    \\
COLMAP poses (all 17)       & 0.0515 & +52\%  \\
Gate3R (ours, $\tau$=0.10)  & \textbf{0.0334} & \textbf{--1.4\%} \\
Oracle (per-scene best)     & 0.0334 & --1.5\% \\
GT poses (upper bound)      & 0.0315 & --7.1\% \\
\midrule
\multicolumn{3}{l}{\textit{Post-hoc analysis (requires GT rotation error):}} \\
good SfM ($\leq$1$^\circ$, N=7)  & 0.0290 & --3.9\%$^\dagger$ \\
poor SfM ($>$1$^\circ$, N=10)    & 0.0673 & +84\%$^\dagger$   \\
\bottomrule
\end{tabular}

}
\end{table}

Table~\ref{tab:colmap} summarizes the results. The gate converts a harmful
strategy (always-prior: $+52\%$ degradation) into a slight improvement
($-1.4\%$): it accepts all 7 low-rotation-error scenes and rejects all 10
high-rotation-error ones, matching oracle selection on 16 of 17 scenes (94\%);
the single mismatch incurs negligible cost (prior-conditioned 0.0277 vs.\
image-only 0.0273). Outcomes across the two SfM tiers span 0.029 to
0.067---a factor of $2.3\times$---confirming that prior-quality variance is
the central challenge motivating selective gating.

\subsection{Ablation and analysis}
\label{sec:ablation}

\begin{figure}[!t]
\centering
\includegraphics[width=\columnwidth]{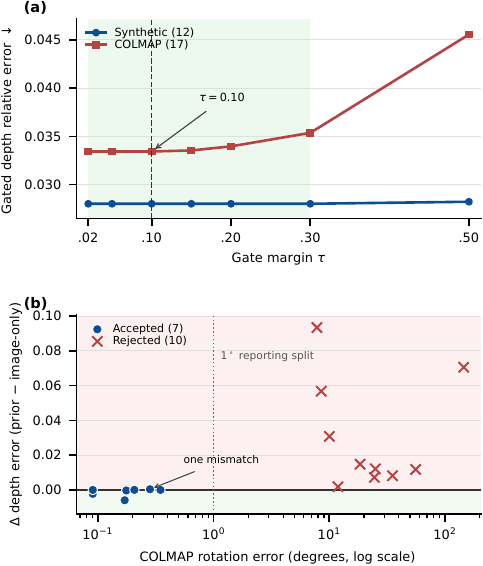}
\caption{Gate analysis. (a) Synthetic error is flat for
$\tau=0.02\text{--}0.30$, whereas real COLMAP error rises beyond $\tau=0.10$;
$\tau=0.50$ reaches 0.0456. (b) All 7 accepted real priors have sub-degree
rotation error; all 10 rejected priors exceed $7.8^\circ$. Rotation error is
not a gate input; the sole oracle mismatch has negligible cost.}
\label{fig:analysis}
\end{figure}

\textbf{Relative vs.\ absolute confidence.} We compare the A/B gate against
an absolute baseline (\emph{Conf-Only}): accept when $c_B>\theta$, with
$\theta=0.194$ selected on the 15 development scenes. Table~\ref{tab:ablation}
shows that Conf-Only is comparable on synthetic evaluation, but is 5.9\%
worse on fresh scenes and 48.7\% worse on real COLMAP priors, where it accepts
16/17 inputs. Absolute confidence is scene-dependent; the relative comparison
normalizes scene difficulty and generalizes without recalibration.

\begin{table}[t]
\centering
\footnotesize
\setlength{\tabcolsep}{3.5pt}
\caption{Relative vs.\ absolute confidence. Depth relative error ($\downarrow$);
gap is Conf-Only relative to A/B. Parentheses report accepted real priors.
Both thresholds are selected on development scenes and frozen.}
\label{tab:ablation}
\begin{tabular}{lccc}
\toprule
Test set & Conf-Only & \textbf{Gate3R (ours)} & Gap \\
\midrule
Synthetic eval. (12) & \textbf{0.0278} & 0.0280 & $-0.7\%$ \\
Fresh synthetic (5)  & 0.0340 & \textbf{0.0321} & $+5.9\%$ \\
Real COLMAP (17)     & 0.0497 (16) & \textbf{0.0334} (7) & $+48.7\%$ \\
\bottomrule
\end{tabular}
\end{table}

\textbf{Threshold sensitivity.} Synthetic performance is identical for
$\tau\in\{0.02\text{--}0.30\}$, while real COLMAP decisions are identical on
the sampled range $\{0.02,0.05,0.10\}$ and gradually degrade thereafter
(Fig.~\ref{fig:analysis}a). Across all synthetic and real conditions, accepted
configurations have confidence margins $c_A - c_B \le 0.0144$, while rejected
ones have margins $\ge 0.1369$---a $9\times$ separation with zero overlap,
explaining the gate's robustness to the exact choice of $\tau$ within the flat
range.

\textbf{Prior modality.} On seven successful COLMAP scenes, providing only
poses yields depth\_rel 0.029, while bundling COLMAP's
sparse depth (0.03--0.18\% coverage) degrades it to 0.091, a $3.1\times$
increase: sparse depth below the training distribution acts as
out-of-distribution noise. A practical recommendation follows: when using
SfM, provide only the recovered poses.

\section{Conclusion}
\label{sec:conclusion}
\balance

We introduced selective prior utilization for feed-forward 3D reconstruction
and proposed a training-free confidence gate that compares model outputs with
and without priors. With zero additional parameters at $1.67\times$ total
model cost, the gate improves depth accuracy by 11.0\% under synthetic
corruption, converts a 52\% degradation into a 1.4\% gain on real COLMAP
data with 94\% oracle agreement, and transfers across architectures to Pow3R
without retuning. Our evaluation focuses on ScanNet++ indoor scenes; outdoor
generalization and per-modality gating are natural next steps. Relative
confidence comparison generalizes across scenes where absolute thresholds
overfit. As feed-forward reconstructors increasingly accept optional
conditioning~\cite{keetha2025mapanything,jang2025pow3r}, principled
prior-quality assessment becomes essential, and our gate provides a simple,
parameter-free baseline for this problem.

\end{document}